\documentclass[conference]{IEEEtran}
\usepackage{cite}
\usepackage{amsmath}
\usepackage{graphicx}
\usepackage{booktabs}

\usepackage[numbers,comma,sort&compress]{natbib}

\AtBeginDocument{}
\usepackage{caption}
\title{Improving Obstacle Avoidance in NoMaD: Training-Free and Expert-Guided Fine-Tuning}
\author{
\IEEEauthorblockN{Tzuhsuan Huang}
\IEEEauthorblockA{
University of Waterloo\\
\texttt{t254huang@uwaterloo.ca}}
\and
\IEEEauthorblockN{Yi-Tian Hong}
\IEEEauthorblockA{
University of Waterloo\\
\texttt{y38hong@uwaterloo.ca}}
\and
\IEEEauthorblockN{Zihao Wang}
\IEEEauthorblockA{
University of Waterloo\\
\texttt{z2873wang@uwaterloo.ca}}}

\begin{document}
\maketitle

\begin{abstract}
We investigate obstacle avoidance in NoMaD, a goal-conditioned visual navigation policy, through closed-loop driving experiments in CARLA. While NoMaD reliably reaches goals in obstacle-free environments, its performance degrades when obstacles are introduced. Our analysis shows that in most failures none of the sampled trajectory candidates avoids the obstacle, whereas a suitable conditioning context enables the frozen diffusion policy to do so. Building on this finding, we explore two methods: (1) a training-free method that up-weights the goal-fusion contextualized token at inference time, and (2) an expert-guided approach that fine-tunes the visual encoders and Transformer on demonstrations collected by a hybrid expert combining NoMaD, Hybrid A*, and MPPI, while keeping the diffusion policy frozen. Across 60 closed-loop trials per method in Town04 and Town05, the training-free method raises the obstacle-avoidance success rate from 15.0\% (original NoMaD) to 40.0\%, while encoder fine-tuning further reaches 58.3\%.
\end{abstract}

\section{Introduction}
\noindent Goal-conditioned visual navigation policies have made rapid progress in enabling robots to reach target locations from RGB observations without relying on explicit metric maps or pre-built 3D environments. In particular, Navigation with Goal Masked Diffusion (NoMaD)~\cite{sridhar2024nomad} leverages diffusion-based action generation to sample multiple trajectory candidates from a sequence of observation images and a goal image. Although NoMaD reliably performs navigation in obstacle-free environments, its obstacle avoidance behavior is unreliable when obstacles are introduced along the path.

To understand why NoMaD fails to avoid obstacles, we examine how its visual and goal tokens are aggregated into the context vector that conditions the diffusion policy. Our analysis shows that how these tokens are weighted within it shapes obstacle-avoidance behavior, and emphasizing the goal-fusion token effectively guides the frozen diffusion policy toward safer trajectories.

\begin{figure}
    \centering
    \includegraphics[width=1.0\linewidth]{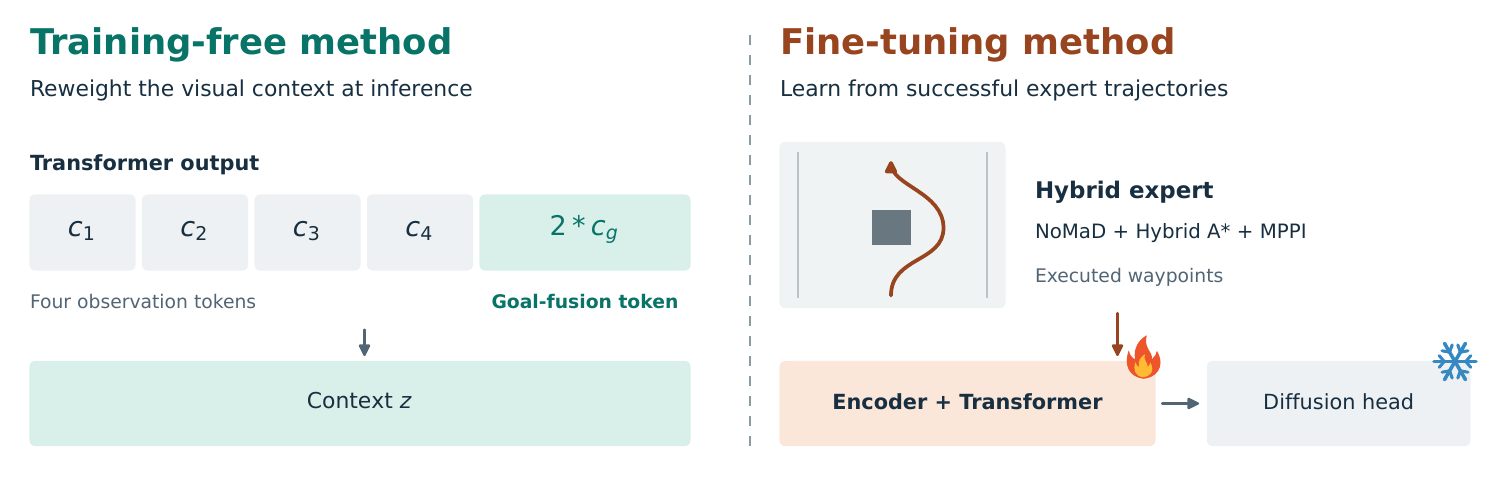}
    \caption{Two approaches to improving obstacle avoidance in NoMaD. \textbf{Left:} During inference, we double the weight of the goal-fusion token relative to each observation token when forming the context vector that conditions the diffusion policy to generate trajectory candidates. \textbf{Right:} We fine-tune the visual encoders and Transformer on expert trajectories collected from the NoMaD, Hybrid A*, and MPPI system.}
    \label{fig:teaser}
\end{figure}

Building on these findings, we explore two strategies to improve NoMaD's obstacle-avoidance capability. As illustrated in Fig.~\ref{fig:teaser}, for the training-free approach, we reweight the goal-fusion token at inference time to guide NoMaD toward generating safer navigation trajectories. For the fine-tuning approach, we perform encoder-only fine-tuning on collision-free trajectories generated with Hybrid A*~\cite{dolgov2010path} and model predictive path integral (MPPI)~\cite{williams2016aggressive}. Across 60 closed-loop driving trials in \texttt{Town04} and \texttt{Town05} in CARLA, our methods raise the obstacle-avoidance success rate from $15.0\%$ (original NoMaD) to $40.0\%$ with the training-free token reweighting method and $58.3\%$ with encoder-only fine-tuning.

In summary, our main contributions are highlighted below:
\begin{itemize}
    \item \textbf{Systematic Failure Analysis:} We conduct a stage-by-stage analysis of NoMaD's inference pipeline, examining trajectory candidate generation, visual feature extraction, and Transformer token aggregation, and identify the goal-fusion contextualized token as a critical component for obstacle-aware conditioning.
    \item \textbf{Training-Free Inference Guidance:} We propose a training-free token-reweighting method that up-weights the goal-fusion token at test time without modifying model weights, boosting the closed-loop obstacle-avoidance success rate in CARLA from 15.0\% to 40.0\%.
    \item \textbf{Expert Data Generation Pipeline:} We design an automated rollout pipeline in CARLA integrating geometric perception from Depth Anything V2~\cite{yang2024depth}, a trajectory safety filter, Hybrid A*, and MPPI control to collect collision-free obstacle-avoidance demonstrations across diverse obstacle layouts.
    \item \textbf{Expert-Guided Encoder Fine-Tuning:} We fine-tune NoMaD's visual encoder on the collected expert trajectories, further increasing the closed-loop success rate to $58.3\%$ across 60 CARLA trials.
\end{itemize}

\section{Related Work}
\noindent \subsection{Goal-Conditioned Visual Navigation} 
\noindent Learning-based visual navigation increasingly relies on foundation-style policies and generative action models trained on broad navigation data. Visual Navigation Transformer (ViNT)~\cite{shah2023vint} provides a general visual navigation backbone across environments, while Navigation with Goal Masked Diffusion (NoMaD)~\cite{sridhar2024nomad} extends this framework with a goal-masked diffusion policy supporting both goal-directed navigation and exploration. Although diffusion policies~\cite{chi2025diffusion} model multimodal trajectories well, end-to-end imitation policies can still collide or pick suboptimal candidates under out-of-distribution obstacles in closed-loop rollouts. We build directly on NoMaD to diagnose and improve closed-loop obstacle avoidance while preserving its pretrained navigation prior.

\subsection{Hybrid Planning for Safe Navigation}
\noindent To ensure safety in learned policies, prior works investigate test-time conditioning and control adjustments~\cite{ho2022classifier, ames2019control}, alongside imitation-based fine-tuning~\cite{ross2011dagger}. While inference-time guidance steers pre-trained policies without updating weights~\cite{ho2022classifier}, interactive imitation methods adapt policy representations using corrective expert rollouts~\cite{ross2011dagger}. Complementarily, classical and sampling-based planners such as Hybrid A*~\cite{dolgov2010path} and MPPI~\cite{williams2016aggressive}, paired with monocular depth estimation such as Depth Anything V2~\cite{yang2024depth}, provide explicit geometric awareness for collision-free trajectory generation. 

Unlike prior works that rely solely on either learned policies or geometric planners, we first exploit inference-time token reweighting within NoMaD and then combine Depth Anything V2~\cite{yang2024depth}, safety filtering, Hybrid A*, and MPPI in CARLA to generate expert demonstrations for fine-tuning.



\section{Methodology}
\noindent We first review NoMaD's inference pipeline in Section~\ref{sec:preliminary} and analyze why it struggles with obstacle avoidance in Section~\ref{sec:analysis}. Based on this analysis, we introduce training-free goal-fusion token reweighting in Section~\ref{sec:training_free}. We then describe the hybrid expert used to generate demonstrations in Section~\ref{sec:data=generation} and formulate expert-guided fine-tuning in Section~\ref{sec:fine-tuning}, comparing diffusion-only and encoder-only fine-tuning to select the better variant for our final closed-loop comparison.

\subsection{Preliminaries}
\label{sec:preliminary}
\noindent NoMaD~\cite{sridhar2024nomad} is a visual navigation policy that uses a diffusion model to generate candidate trajectories. In the goal-conditioned setup, the policy receives four consecutive RGB observations $(I_{t-3}, I_{t-2}, I_{t-1}, I_t)$ and a goal image
$I_g$. An observation encoder $E_o$ maps
each frame to a visual token, while a goal encoder $E_g$ jointly
encodes the latest observation $I_t$ and the goal image $I_g$ to
produce a goal-fusion token:

\begin{align}
    o_{t-i} &= E_o(I_{t-i}), \qquad i=0,\ldots,3, \\
    o_g &= E_g(I_t, I_g).
\end{align}

\noindent Here, $o_{t-3}$ represents the oldest observation and $o_t$ represents the most recent one. These tokens are then processed by a Transformer $T$, allowing each
token to attend to the observation history and the goal representation:

\begin{equation}
    \begin{aligned}
        (c_{t-3}, c_{t-2}, c_{t-1}, c_t, c_g)
        &= T(o_{t-3}, o_{t-2}, o_{t-1}, o_t, o_g).
    \end{aligned}
\end{equation}

\noindent Here, $c$ denotes the contextualized token. The
original policy averages all five tokens to obtain the
conditioning vector $z$:

\begin{equation}
    z = \frac{1}{5}\left(\sum_{i=0}^{3} c_{t-i} + c_g\right).
    \label{eq:nomad-context}
\end{equation}

\noindent During inference, the diffusion policy generates eight candidate
trajectories conditioned on the same context vector $z$. Let
$D_\theta$ denote the full conditional denoising process, which maps each of the eight independent Gaussian noise samples $\epsilon^{(k)}$ to a candidate sequence of future waypoints $\tau^{(k)}$:

\begin{equation}
\begin{aligned}
    \epsilon^{(k)} &\sim \mathcal{N}(\mathbf{0},\mathbf{I}), \\
    \tau^{(k)} &= D_\theta(\epsilon^{(k)}, z),
\end{aligned}
\qquad \text{for } k=1,\ldots,8.
\end{equation}

\noindent NoMaD then selects the first candidate $\tau^{(1)}$ as the reference trajectory for the controller.

\subsection{Analysis}
\label{sec:analysis}

\begin{figure*}[t]
    \centering
    \includegraphics[width=\textwidth]{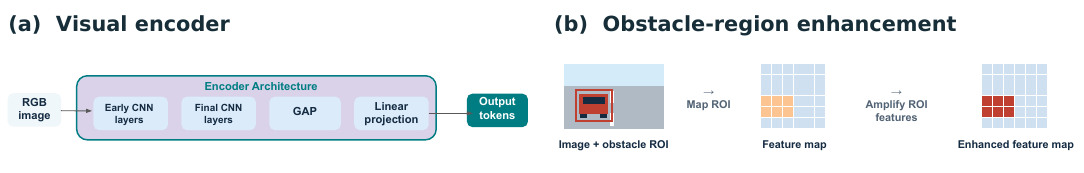}
    \caption{Visual feature extraction and obstacle-region enhancement.
    (a) The encoder maps an RGB image to an observation token through
    convolution, global average pooling (GAP), and linear projection.
    (b) We map a ground-truth obstacle mask onto a feature map and
    amplify the activations within the resulting region of interest
    (ROI).}
    \label{fig:enc-methods}
\end{figure*}
\noindent To diagnose why NoMaD struggles with obstacle avoidance, we conduct targeted experiments in CARLA using evaluation splits distinct from the main closed-loop benchmark in Section~\ref{sec:exp}.

\noindent\textbf{Does the policy generate an avoidance trajectory but fail to select it?} We collect predictions from 513 CARLA scenes, each containing 20 random seeds. For each seed, NoMaD selects eight potential paths from the same context $z$, and we compare each path to the path created from the same seed and backdrop without the obstacle. A path is considered avoiding if, $0.5\,\text{m}$ ahead of the vehicle, it shifts laterally away from the obstruction by at least $1\,\text{cm}$, a criterion that accommodates for minor variations between repeated observations. We examine 6,689 sets of eight pathways through left- and right-side obstacles. After eliminating 151 incomplete sets, calculate the average within each scene before weighing scenes equally. In 18.4\% of situations, the primary path shifts away; 10.6\%, just an alternative candidate does; and 71\%, no path shifts away. A better selection rule could help in some cases, but in most cases no outward path is generated.

\noindent\textbf{How much obstacle information is retained in the encoder?} As shown in Fig.~\ref{fig:enc-methods}(a), the encoder maps each image to an observation token through CNN layers, global average pooling (GAP), and a linear projection. Across 3 backgrounds and 9 obstacle configurations per background, we pass paired observations with and without the obstacle at matching vehicle poses through the encoder. We estimate the \emph{response onset}: the distance at which the obstacle-induced feature change consistently exceeds background fluctuations, based on obstacle-free replay pairs. As shown in Table~\ref{tab:enc-stages}(a), all stages detect the obstacle in all 27 sequences, but the median onset drops from $29.46\,\text{m}$ in early CNN layers to $19.70\,\text{m}$ at the observation token, meaning deeper features react later.

\noindent\textbf{Can we read the obstacle's position from the features?} We fix the background and vehicle pose, with the stationary obstacle located to the left, center, or right of the vehicle, and train a ridge-regularized \emph{linear probe} (penalty $0.1$) on features from the most recent frame at each encoder stage. The data span three obstacle types and three distance ranges; in each of nine folds, we test on one held-out type and distance band (15 placements) and train on 60 placements from neither.

\begin{table}[t]
    \centering
    \caption{Obstacle response and position classification across encoder stages. (a) Median onset distance across sustained obstacle approaches. (b) Left, center, or right classification accuracy averaged over nine held-out folds.}
    \label{tab:enc-stages}
    \footnotesize
    \begin{tabular*}{\columnwidth}{@{\extracolsep{\fill}}lcc@{}}
        \toprule
        \multicolumn{3}{@{}l}{\textit{(a) Response during obstacle approaches}} \\
        Representation & Responses & Onset (m) \\
        \midrule
        Early CNN features    & 27/27 & 29.46 \\
        Final CNN (pre-GAP)   & 27/27 & 23.90 \\
        After GAP             & 27/27 & 21.50 \\
        Observation token     & 27/27 & 19.70 \\
        \midrule
        \multicolumn{3}{@{}l}{\textit{(b) Localization from fixed-pose observations}} \\
        Representation & \multicolumn{2}{c@{}}{Location accuracy} \\
        \midrule
        Early CNN (block 2)   & \multicolumn{2}{c@{}}{85.19\%} \\
        Middle CNN (block 8)  & \multicolumn{2}{c@{}}{78.52\%} \\
        Final CNN (pre-GAP)   & \multicolumn{2}{c@{}}{66.67\%} \\
        After GAP             & \multicolumn{2}{c@{}}{62.22\%} \\
        Observation token     & \multicolumn{2}{c@{}}{57.04\%} \\
        \bottomrule
    \end{tabular*}
\end{table}

\begin{table}[t]
    \centering
    \caption{Successful closed-loop obstacle passages under
    obstacle-region feature amplification, evaluated across nine
    matched trials.}
    \label{tab:enc-passage}
    \footnotesize
    \begin{tabular*}{\columnwidth}{@{\extracolsep{\fill}}lcc@{}}
        \toprule
        Configuration & Passages / trials \\
        \midrule
        Baseline NoMaD                 & 0/9  \\
        Amplify early-layer region     & 0/9  \\
        Amplify middle-layer region    & 0/9  \\
        Amplify deep-layer region      & 0/9  \\
        \bottomrule
    \end{tabular*}
\end{table}

As shown in Table~\ref{tab:enc-stages}(b), the precision decreases from $85.19\%$ in the early features of CNN to $57.04\%$ at the observation token, but remains well above chance, so coarse position cues persist despite spatial compression.

\noindent\textbf{Does amplifying obstacle features guide the policy toward safer trajectories?} Since encoder features retain obstacle information, we use the ground-truth obstacle mask to locate the obstacle region on a feature map and amplify activations inside it at one CNN layer at a time (Fig.~\ref{fig:enc-methods}(b)). As shown in Table~\ref{tab:enc-passage}, the baseline and all three amplification variants achieve zero successful passages in nine matched trials, suggesting that boosting obstacle-region activations alone is insufficient.

\noindent\textbf{Can a different context elicit a better trajectory?} We first test whether the frozen diffusion policy can generate a desired avoidance trajectory. Given an externally specified safe trajectory $\tau^\star$, we optimize the context starting from $z$ for a diffusion noise sample $\varepsilon$:

\begin{equation}
    z^\star = \arg\min_{\tilde z}
    \mathcal{L}_{\mathrm{path}}\!
    \left(D_\theta(\varepsilon,\tilde z),\,\tau^\star\right),
    \label{eq:context-diagnostic}
\end{equation}

\noindent where $\mathcal{L}_{\mathrm{path}}$ measures the trajectory discrepancy and $\theta$ remains fixed. Across three CARLA obstacle cases, the original context yields safe goal completion in none, whereas the optimized contexts succeed in all three, including under unseen diffusion noise. Because this requires $\tau^\star$, it serves only as a diagnostic, but shows that the frozen policy can express the desired trajectory.

We then evaluate all $31$ ($2^5-1$) subsets of $\{c_{t-3},c_{t-2},c_{t-1},c_t,c_g\}$ by averaging each into a context and comparing the resulting trajectory with the desired path. Relative to using all five tokens, removing $c_{t-1}$ reduces path error by $0.8\,\text{cm}$, whereas removing $c_g$ increases it by $4.7\,\text{cm}$, the largest penalty for any single token. This motivates giving $c_g$ greater influence while retaining the full observation history.

\subsection{Training-Free Goal-Fusion Reweighting}
\label{sec:training_free}
\noindent Based on our analysis, we assign the goal-fusion contextualized
token $c_g$ twice the weight of each observation token when
forming the context vector:

\begin{equation}
    z_{\mathrm{ours}}
    = \frac{1}{6}
      \left(\sum_{i=0}^{3} c_{t-i} + 2c_g\right),
    \label{eq:training-free-context}
\end{equation}

\noindent where $c$ denotes the contextualized observation
tokens. During inference, we condition the frozen diffusion policy
$D_\theta$ on $z_{\mathrm{ours}}$ to sample eight candidate
trajectories:

\begin{equation}
\begin{aligned}
    \epsilon^{(k)} &\sim \mathcal{N}(\mathbf{0},\mathbf{I}), \\
    \tau^{(k)} &= D_\theta(\epsilon^{(k)}, z_{\mathrm{ours}}),
\end{aligned}
\qquad \text{for } k=1,\ldots,8,
\label{eq:training-free-sampling}
\end{equation}

\noindent and follow the baseline method to select the first candidate
$\tau^{(1)}$ for execution.


\subsection{Expert Data Generation}
\begin{figure}[t]
  \centering
  \includegraphics[width=\linewidth]{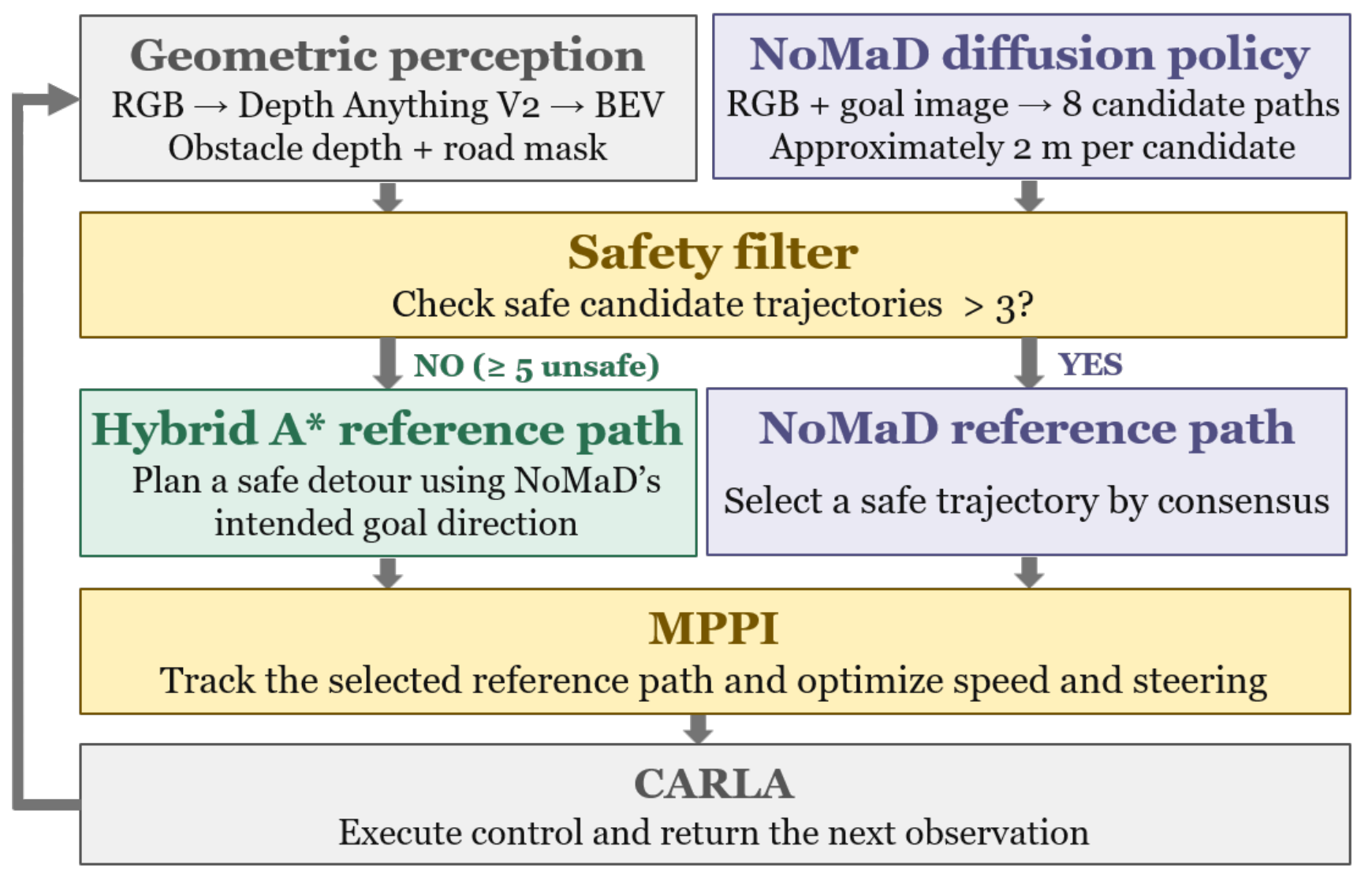}
  \caption{Hybrid expert for demonstration generation. }
  \label{fig:expert_pipeline}
\end{figure}
\label{sec:data=generation}
\noindent To generate collision-free demonstrations for fine-tuning, we build a hybrid expert that combines NoMaD with the Hybrid $A^{*}$~\cite{dolgov2010path} planner and model predictive path integral (MPPI) control~\cite{williams2016aggressive} as shown in Fig.~\ref{fig:expert_pipeline}. At each control step, the current RGB image is passed to Depth Anything V2 [4] to estimate monocular depth, which is projected into a bird's-eye-view (BEV) occupancy grid of obstacles. A road mask is then applied to restrict the grid to the drivable region. Meanwhile, the original NoMaD policy receives the four most recent observations and the goal image and samples eight candidate trajectories, each spanning approximately 2 m ahead of the vehicle.

A safety filter then compares each candidate to the BEV grid, labeling it as unsafe if it contacts an obstacle cell when extended up to 6 meters ahead of the vehicle. If more than three of the eight options are safe, NoMaD's intended path is deemed dependable, and a reference path is chosen from the safe candidates by consensus. Otherwise, Hybrid A* plans a collision-free detour within the drivable region of the BEV grid toward a target aligned with NoMaD's intended goal direction, so that the expert avoids the obstacle while preserving the navigation intent of the learned policy.

In both cases, the selected reference path is tracked by an MPPI controller, which samples control sequences and optimizes steering and speed with respect to costs including path-tracking error, obstacle proximity, and control smoothness. CARLA executes the resulting command and returns the next observation, closing the loop.

\subsection{Expert-Guided Fine-Tuning}
\label{sec:fine-tuning}

\noindent The preceding analysis indicates that visual conditioning plays an important role in obstacle avoidance. Expert-guided fine-tuning extends
this analysis by using expert demonstrations to adapt either the
conditional action generator or the visual representation. Two strategies
are examined: diffusion-only fine-tuning, which updates trajectory
generation while retaining the pretrained visual representation, and
encoder-only fine-tuning, which updates the image encoders and Transformer
while keeping the diffusion head fixed. Both variants are initialized
independently from the original NoMaD pre-trained weights.

\noindent\textbf{Expert demonstrations and training objective.}
Expert demonstrations consist of successful obstacle-avoidance rollouts
collected in CARLA using a hybrid system combining NoMaD, Hybrid A*,
and MPPI. NoMaD and Hybrid A* provide alternative reference paths for
the same MPPI controller. The supervision is constructed from the
vehicle's executed motion rather than directly from the reference paths.
Each training sample consists of four consecutive RGB observations and a goal image, with eight normalized two-dimensional motion increments. The
dataset combines fixed and shifted obstacle layouts; its composition
and training--validation split are reported in the experimental setup.

Using executed motion as supervision associates each visual observation
with the subsequent vehicle response under closed-loop control. The
resulting targets incorporate the effects of trajectory tracking rather
than assuming that a planned reference path is followed exactly. This
provides a common demonstration source for both adaptation strategies,
while allowing the learned policies to be evaluated independently of
the expert planner and controller.

Let $x=(I_{t-3},I_{t-2},I_{t-1},I_t,I_g)$ denote the visual input and
$z_\phi=E_\phi(x)$ the conditioning vector, where $E_\phi$ includes the
image encoders and Transformer. The expert action sequence $a_0$ is a
real-valued $8\times2$ matrix. A diffusion timestep $k$ and Gaussian noise
$\epsilon\sim\mathcal{N}(0,I)$ are sampled to obtain
\begin{equation}
    a_k=\sqrt{\bar{\alpha}_k}\,a_0
        +\sqrt{1-\bar{\alpha}_k}\,\epsilon,
    \label{eq:noise}
\end{equation}
where $\bar{\alpha}_k$ is the cumulative noise-schedule coefficient.
The noise predictor $\epsilon_\theta$ receives the noisy actions,
diffusion timestep, and visual context. Both variants minimize the same
mean squared error (MSE) between predicted and sampled noise:
\begin{equation}
    \mathcal{L}(\phi,\theta)=
    \mathop{\mathrm{E}}_{x,a_0,k,\epsilon}\!\left[
    \frac{1}{16}\left\|
    \epsilon_\theta(a_k,k,z_\phi)-\epsilon
    \right\|_F^2\right].
    \label{eq:loss}
\end{equation}
Here, $\mathrm{E}$ denotes expectation over training samples, diffusion
timesteps, and Gaussian noise. Goal conditioning remains enabled
throughout training. This objective learns from demonstrated avoidance
motions without introducing an explicit collision penalty.

\noindent\textbf{Diffusion-only fine-tuning.}
The first variant tests whether the pretrained visual representation is
sufficient for learning obstacle-avoidance motions by adapting the action
generator alone. The image encoders and Transformer remain frozen, and
$z_\phi$ is computed without gradient tracking through the visual network.
The context is then supplied to the trainable diffusion head, which
learns to predict the noise added to the expert action sequence. Only
the noise predictor parameters $\theta$ are updated, using AdamW with a
learning rate of $10^{-5}$; all remaining model parameters are held fixed.

This variant allows the action generator to adapt its use of the existing
visual context. However, the visual network cannot learn to encode
obstacle cues more effectively during this training. If the pretrained
context does not adequately represent a relevant obstacle, updating the
diffusion head alone may therefore be insufficient. This possibility
motivates the comparison across obstacle sizes in Section ~\ref{sec:training-free}.

\noindent\textbf{Encoder-only fine-tuning.}
The second variant instead adapts the visual conditioning network. It is
motivated by the diagnostic finding that a suitable context can elicit
avoidance trajectories from the frozen diffusion policy. Both image
encoders and the Transformer are updated, while the diffusion head
and all other model parameters remain fixed. The visual context
$z_\phi$ is computed with gradient tracking, and the frozen noise
predictor evaluates the same objective in Eq.~\eqref{eq:loss}.
Gradients propagate through the noise predictor to $z_\phi$ and then
to the visual parameters $\phi$. Freezing the diffusion weights thus
does not prevent the loss from supervising the visual network. The
visual parameters $\phi$ are optimized using AdamW with a learning
rate of $10^{-6}$. Encoder-only training starts from
the original pretrained model, not from the diffusion-only checkpoint.

Both variants use AdamW, a batch size of eight, and gradient-norm
clipping at 1.0. Checkpoint selection is based on the lowest validation
noise-prediction MSE for each training run.
Table~\ref{tab:ft-training} summarizes the training settings and selected
checkpoints. At evaluation time, both policies use the original PD
controller, without the hybrid expert as an online fallback.

\begin{table}[t]
    \centering
    \caption{Fine-tuning settings and checkpoint selection. Both variants
    start independently from original NoMaD.}
    \label{tab:ft-training}
    \footnotesize
    \setlength{\tabcolsep}{4pt}
    \begin{tabular*}{\columnwidth}{@{\extracolsep{\fill}}lcc@{}}
        \toprule
        Setting & Diffusion-only & Encoder-only \\
        \midrule
        Image encoders & Frozen & Trainable \\
        Transformer & Frozen & Trainable \\
        Diffusion head & Trainable & Frozen \\
        Trainable parameters & 3.85M & 15.18M \\
        Learning rate & $10^{-5}$ & $10^{-6}$ \\
        Batch size & 8 & 8 \\
        Gradient-norm limit & 1.0 & 1.0 \\
        Best epoch / epochs run & 3 / 6 & 10 / 10 \\
        Best validation MSE & 0.001519 & 0.001527 \\
        \bottomrule
    \end{tabular*}
\end{table}

\begin{table}[t]
\caption{Closed-Loop Obstacle-Avoidance Success Across Three Towns}
\label{tab:three_towns_reweighting}
\centering
\footnotesize
\begin{tabular*}{\columnwidth}{@{\extracolsep{\fill}}lcc@{}}
\toprule
Environment & Baseline & Goal-Fusion Reweighting \\
\midrule
\texttt{Town03} & $8/27$ ($29.6\%$) & $18/27$ ($66.7\%$) \\
\texttt{Town04} & $4/27$ ($14.8\%$) & $5/27$ ($18.5\%$) \\
\texttt{Town05} & $4/27$ ($14.8\%$) & $11/27$ ($40.7\%$) \\
\midrule
\textbf{Overall} & \textbf{16/81 (19.8\%)} & \textbf{34/81 (42.0\%)} \\
\bottomrule
\end{tabular*}
\end{table}

\noindent\textbf{Comparison of fine-tuning strategies.}
The selected checkpoints are evaluated under 60 matched closed-loop
conditions in Town10HD\_Opt: three obstacle sizes, four combinations
of longitudinal ($\pm1.5$\,m) and lateral ($\pm0.15$\,m) offsets,
and five diffusion seeds (30--34). Each obstacle size accounts for
20 trials per model. Success requires reaching within 2.5\,m of the goal without a collision;
road-boundary violations are recorded separately.

Table~\ref{tab:ft-training} shows that the selected checkpoints had similar validation noise-prediction errors, despite having varied closed-loop behaviors. The training objective assesses denoising accuracy on expert action windows, while closed-loop success relies on the sequence of observations and predicted trajectories.
While validation MSE is beneficial for checkpoint selection, it does not fully capture obstacle-specific navigation performance.

\section{Experiments}
\label{sec:exp}
\subsection{Experimental Setups and Implementation Details}
\noindent 
\textbf{Expert Data Collection.} We run the hybrid expert (Section III-D) in \texttt{Town10HD\_Opt} and retain only episodes in which the vehicle successfully avoids the obstacle and reaches the goal; failed or colliding rollouts are discarded. To increase data diversity, we vary obstacle placements across two collection stages: V2 uses fixed obstacle layouts (58 episodes, 21,967 windows), and V3 shifts obstacle positions between episodes as a form of data augmentation (118 episodes, 44,312 windows), yielding 66,279 windows from 176 episodes in total.  \texttt{Town10HD\_Opt} is distinct from the main evaluation towns (\texttt{Town04} and \texttt{Town05}).

\textbf{Training Samples and Fine-Tuning Protocol.} Each training sample is a sliding window over a successful episode. The input includes four successive RGB observations and the goal image, whereas the target is the vehicle's eight-step trajectory, expressed as normalized two-dimensional motion increments. Training employs 57,912 windows from 153 episodes, whereas validation uses 8,367 windows from 23 episodes including held-out V3 obstacle geometry. The fine-tuned model is deployed in CARLA with the original NoMaD PD controller. No Hybrid A*, MPPI, or depth estimation are employed during testing, allowing the evaluation to focus solely on the learned policy. 

\begin{figure}[t]
\centering
\includegraphics[width=.48\columnwidth]{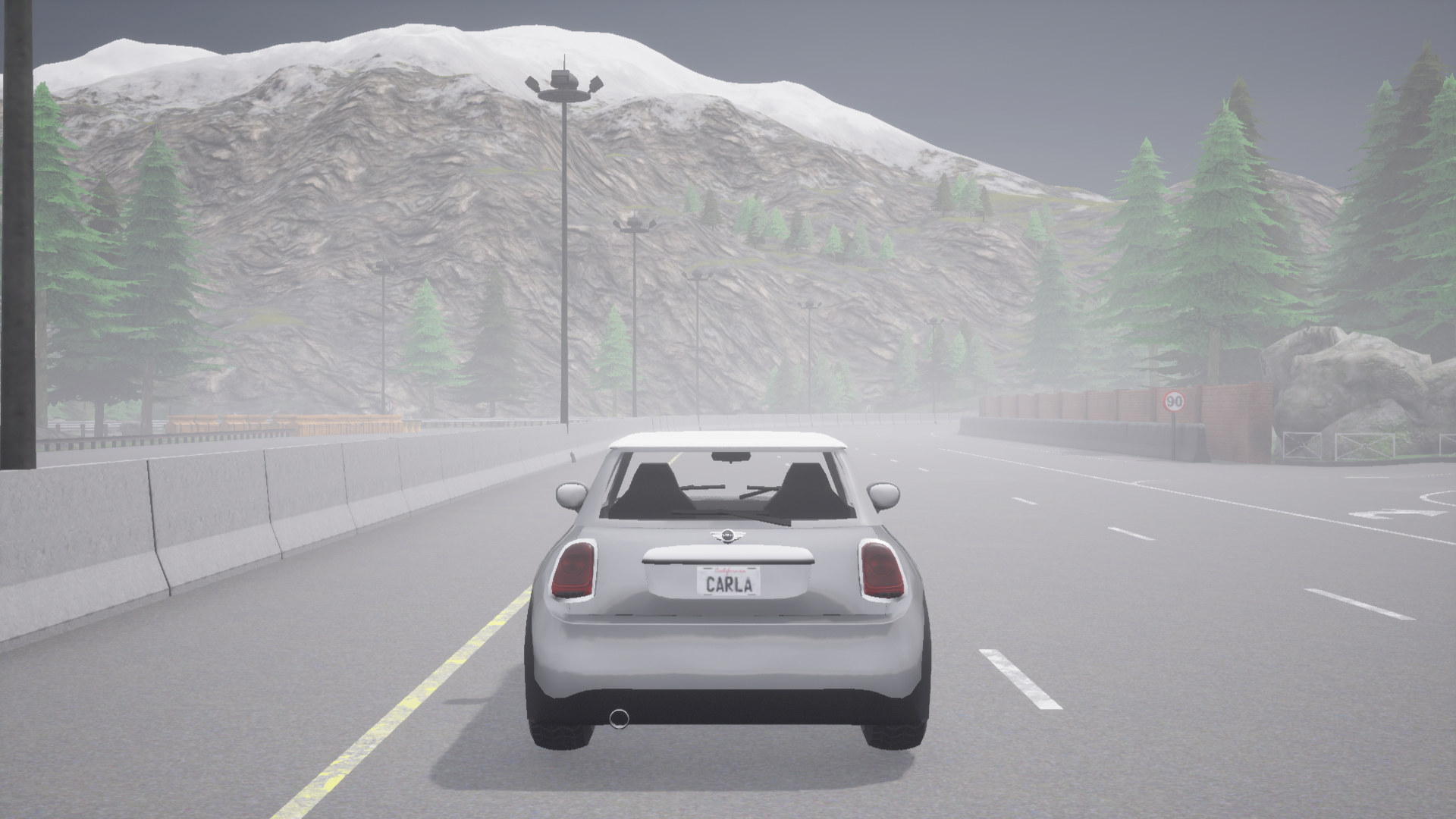}\hfill
\includegraphics[width=.48\columnwidth]{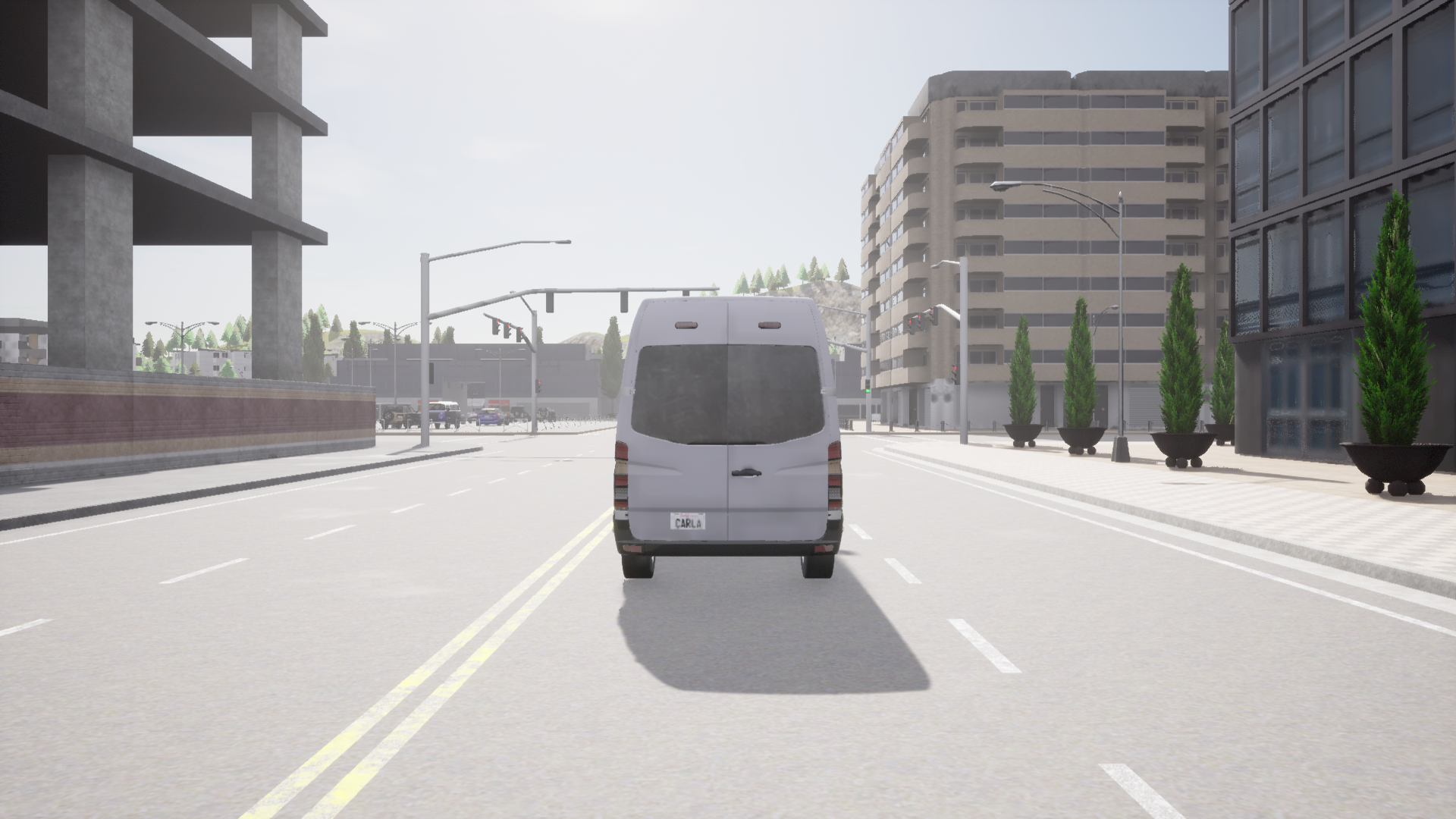}
\caption{Ego-camera views of a medium obstacle in Town04 (left) and
a large obstacle in Town05 (right).}
\label{fig:scenes}
\end{figure}

\noindent \textbf{Closed-Loop Evaluation.} Our evaluation compares encoder-only fine-tuning to training-free token reweighting, as well as the original baseline and hybrid planner reference, in \texttt{Town04} (spawn 85) and \texttt{Town05} (spawn 102) with three obstacle sizes and ten seeds per size and town (60 trials in total). In \texttt{Town04} and \texttt{Town05}, a trial is considered successful if the vehicle clears the obstacle and stays inside the lane borders. In \texttt{Town10HD\_Opt}, success requires reaching within $2.5\,\text{m}$ of the goal without a collision (road-boundary violations are recorded separately). Fig.~\ref{fig:scenes} shows representative starting views. 
All experiments use the CARLA-tuned version of NoMaD.

\subsection{Training-Free Experimental Results}
\label{sec:training-free}

To evaluate how much our training-free goal-fusion reweighting improves over the baseline policy, we conduct an independent closed-loop evaluation across three towns (\texttt{Town03}, \texttt{Town04}, and \texttt{Town05}; 27~episodes per town). As shown in Table~\ref{tab:three_towns_reweighting}, reweighting increases the overall obstacle-avoidance success rate from $19.8\%$ to $42.0\%$.

\subsection{Fine-Tuning Experimental Results}
\label{sec:training-free}

\begin{table}[t]
    \centering
    \caption{Matched closed-loop results in Town10HD\_Opt.
    Entries report successful trials / total trials (success rate).
    Success requires collision-free arrival within 2.5\,m of the goal.}
    \label{tab:ft-results}
    \footnotesize
    \setlength{\tabcolsep}{3pt}
    \begin{tabular*}{\columnwidth}{@{\extracolsep{\fill}}lccc@{}}
        \toprule
        Obstacle size & Original NoMaD & Diffusion-only & Encoder-only \\
        \midrule
        Small   & 2/20 (10.0\%) & 6/20 (30.0\%)  & 16/20 (80.0\%) \\
        Medium  & 0/20 (0\%) & 19/20 (95.0\%) & 16/20 (80.0\%) \\
        Large   & 4/20 (20.0\%) & 19/20 (95.0\%) & 15/20 (75.0\%) \\
        \midrule
        Overall & 6/60 (10.0\%) & 44/60 (73.3\%) & 47/60 (78.3\%) \\
        \bottomrule
    \end{tabular*}
\end{table}

\begin{table}[t]
\caption{Obstacle-Avoidance Success Rate in \texttt{Town04} and \texttt{Town05}.}
\label{tab:towns}
\centering
\footnotesize
\begin{tabular*}{\columnwidth}{@{\extracolsep{\fill}}lccc@{}}
\toprule
Method & \texttt{Town04} & \texttt{Town05} & Overall \\
\midrule
Original NoMaD & $26.7\%$ & $3.3\%$ & $15.0\%$ \\
Training-Free Method & $36.7\%$ & $43.3\%$ & $40.0\%$ \\
Encoder Fine-Tuning  & $50.0\%$ & $66.7\%$ & $58.3\%$ \\
NoMaD + Hybrid A* + MPPI & $90.0\%$ & $76.7\%$ & $83.3\%$ \\
\bottomrule
\end{tabular*}
\end{table}

Table~\ref{tab:ft-results} shows that diffusion-only fine-tuning
performs well on medium and large obstacles but struggles with small
obstacles. Encoder-only fine-tuning improves small-obstacle success by
50\%, while reducing medium- and large-obstacle success
by 15\% and 20\%, respectively. The small-obstacle gain
 overcomes these decreases overall, resulting in three
more successful trials and a five-percentage-point improvement. As a result, the comparison shows that performance is redistributed among barrier categories rather than increasing uniformly.

The small-obstacle improvement matches the motivation for implementing visual conditioning. Encoder adaptation, which changes the observation and goal representations under expert supervision, can provide more informative cues for avoidance decisions than a fixed visual representation. However, closed-loop results do not reveal which characteristics changed or if obstacle localization improved. The evidence suggests that encoder adaptation has a practical benefit in small-obstacle scenarios, but does not provide a clear explanation of how it works.

Encoder-only fine-tuning improves collision-free arrival performance across different obstacle sizes. The success rate ranges from 75.0\% to 80.0\%, compared to diffusion-only fine-tuning's 30.0\% to 95.0\% range. The narrower range indicates significant improvement in the weakest category, while maintaining consistent performance on medium and large obstacles. Although diffusion-only is still more effective in the latter two categories, encoder-only has a slightly higher overall success rate and less obvious small-obstacle shortcomings.

To compare the fine-tuned NoMaD variation with the original policy, training-free reweighting, and hybrid expert system, we utilize the encoder-only checkpoint.

\subsection{Comparison of All Methods}
\noindent Table~\ref{tab:towns} compares encoder-only fine-tuning to the training-free method in \texttt{Town04} and \texttt{Town05}, as well as the  baseline and hybrid planner references. Each method performs $30$ trials per town. The training-free token reweighting method improves total success from $15.0\%$ to $40.0\%$, whereas encoder-only fine-tuning achieves $58.3\%$.

\begin{figure}[t]
\centering
\includegraphics[width=\columnwidth]{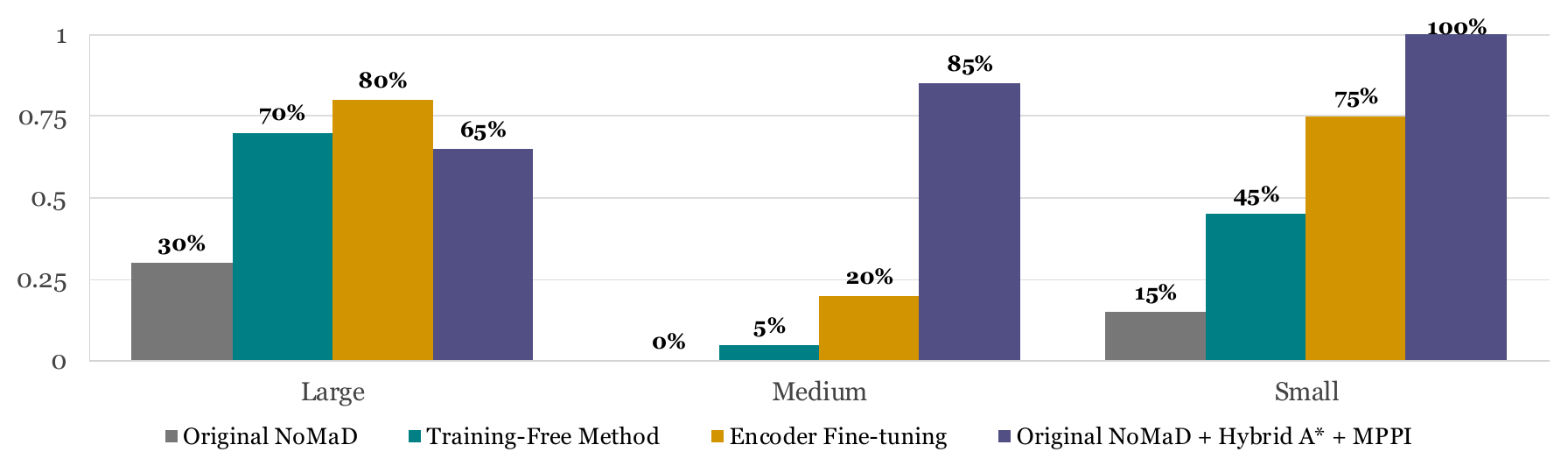}
\caption{Obstacle-avoidance success rates across obstacle sizes combined over \texttt{Town04} and \texttt{Town05} (20 trials per obstacle size and method).}
\label{fig:size_breakdown}
\end{figure}

Fig.~\ref{fig:size_breakdown} illustrates the combined \texttt{Town04} and \texttt{Town05} success rates for large, medium, and small obstacles. Both proposed methods exceed the baseline on small and large obstacles, with encoder-only fine-tuning achieving $75\%$ on small obstacles and $80\%$ on large obstacles. Medium obstacles remain challenging for both methods when compared to the hybrid planner ($85\%$).

\section{Discussion}
\noindent 

\textbf{Limitations.} Despite the improvements in obstacle avoidance, certain restrictions persist. The camera's field of view and the size of the obstacles affect navigation performance. A wider FOV enhances small-obstacle avoidance but degrades performance on large obstacles, while medium-sized obstacles remain difficult for learning-based approaches. In addition, depth estimation mistakes can have an impact on trajectory safety evaluation and the quality of expert navigation data utilized for fine-tuning.  Lastly, the evaluation is limited to two CARLA towns with defined obstacle positions, leaving the proposed approaches' generalizability to unknown situations untested. 

\textbf{Future work.} Future study will focus on collecting more diverse expert demonstrations, strengthening resilience to depth estimate errors and variations in camera FOV, and increasing generalization to unseen settings.

\section{Conclusion}
\noindent This study improves the obstacle avoidance capability of NoMaD through training-free guidance and expert-guided fine-tuning. Encoder fine-tuning achieves a success rate of 58.3\%, outperforming both the training-free approach (40.0\%) and the original NoMaD (15.0\%). The hybrid planning framework integrating NoMaD, Hybrid A*, and MPPI achieves the highest success rate of 83.3\%, serving as the expert that generates the fine-tuning demonstrations.

\bibliographystyle{IEEEtran}
\bibliography{references}
\end{document}